\pdfoutput=1
\documentclass[10pt,twocolumn,letterpaper]{article}

\usepackage[pagenumbers]{preprint}
\usepackage{xspace}
\usepackage{multirow}
\usepackage{colortbl}
\usepackage{pifont}
\usepackage{placeins}
\newcommand{\ours}{LIVA\xspace}
\newcommand{\equalcontrib}{\textsuperscript{*}}

\newcommand{\correspondingauthor}{\textsuperscript{\textdaggerdbl}}

\usepackage{amsmath,amsfonts,bm}

\def\eqref#1{equation~\ref{#1}}

\def\1{\bm{1}}

\def\rvepsilon{{\bm{\epsilon}}}

\def\rvv{{\mathbf{v}}}

\def\rvx{{\mathbf{x}}}

\def\rvz{{\mathbf{z}}}

\def\vmu{{\bm{\mu}}}
\def\vsigma{{\bm{\sigma}}}

\DeclareMathAlphabet{\mathsfit}{\encodingdefault}{\sfdefault}{m}{sl}
\SetMathAlphabet{\mathsfit}{bold}{\encodingdefault}{\sfdefault}{bx}{n}

\definecolor{linkblue}{rgb}{0.21,0.49,0.74}
\usepackage[
  breaklinks,
  colorlinks,
  allcolors=linkblue,
  pdftitle={Easier to Read, Easier to Draw: Selectively Shaping Generative Latent Space with Vision-Language Supervision},
  pdfauthor={},
  pdfsubject={},
  pdfkeywords={},
  pdfcreator={},
  pdfproducer={}
]{hyperref}

\title{Easier to Read, Easier to Draw: Selectively Shaping Generative Latent Space with Vision-Language Supervision}

\author{
Shizhan Liu\equalcontrib\textsuperscript{1}\quad
Zhuoyi Yang\equalcontrib\textsuperscript{2}\quad
Yuqing Cheng\textsuperscript{3}\quad
Jiayan Teng\textsuperscript{2}\quad
Wendi Zheng\textsuperscript{2}\\
Jiazheng Xu\textsuperscript{2}\quad
Jie Tang\correspondingauthor\textsuperscript{2}\\[4pt]
\textsuperscript{1}Z.ai, Beijing, China\quad
\textsuperscript{2}Tsinghua University, Beijing, China\\
\textsuperscript{3}Central Conservatory of Music, Beijing, China
}

\begin{document}
\maketitle
\begingroup
\renewcommand{\thefootnote}{\fnsymbol{footnote}}
\footnotetext[1]{Equal contribution. \correspondingauthor Corresponding author.}
\endgroup

\begin{abstract}
The latent space of a VAE is crucial for diffusion model convergence.
Existing methods seek to facilitate downstream diffusion training by enhancing latent semantics, but fail to incorporate rich semantic supervision while preserving reconstruction fidelity.
In this paper, we find that supervision from a vision-language model (VLM) can not only provide a better balance between semantic supervision and reconstruction fidelity but also selectively enhance specific latent semantics, thereby improving generation quality in the corresponding domains.
We train a Language-Informed Visual Autoencoder (LIVA) under this paradigm and significantly improve the reconstruction-generation trade-off. Under matched training budgets, LIVA outperforms the FLUX.2 VAE in reconstruction PSNR by \textbf{2.4 dB} on ImageNet, \textbf{2.5 dB} on OmniDocBench, and \textbf{4.2 dB} on our DetailBench, while improving the average generation score by \textbf{6.1\%}. The code is publicly available at \url{https://github.com/zai-org/LIVA}.
\end{abstract}

\suppressfloats[t]
\section{Introduction}
\label{sec:intro}

\begin{figure}[t]
\centering
\includegraphics[width=\linewidth]{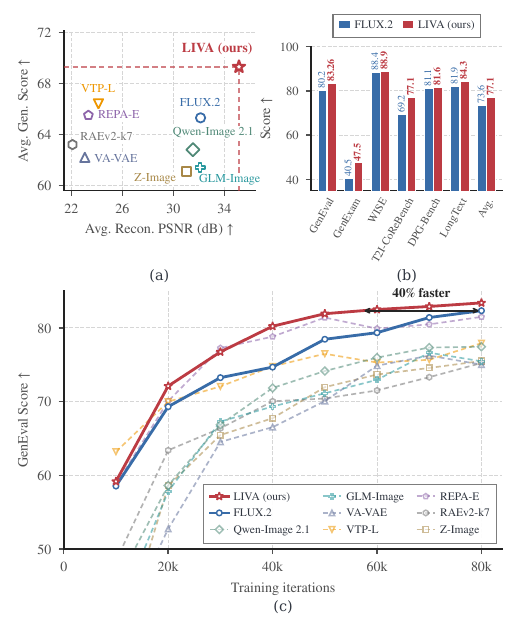}
\caption{LIVA improves both reconstruction and generation.
(a) LIVA achieves a better reconstruction-generation trade-off, measured by average reconstruction PSNR across three benchmarks and average generation score across five benchmarks. Diffusion models are trained at $256^2$ resolution with 70B image tokens. (b) With further diffusion training at $512^2$ resolution on 45B image tokens, LIVA achieves significantly better generation scores than the FLUX.2 VAE~\cite{flux2}. (c) LIVA accelerates diffusion convergence by 40\% compared with the FLUX.2 VAE.}
\label{fig:teaser}
\end{figure}

Image VAEs play a crucial role in image generation with latent diffusion models~\cite{flux2,qwen_image2,glm_image}.
Beyond reducing the computational cost of diffusion models through a compact bottleneck, they map pixel information into a more diffusion-friendly space, thereby accelerating convergence~\cite{pixeldit2,latent_forcing}.
In this paper, we use \textbf{diffusability}~\cite{SELoss} to denote the ease of training diffusion models in a VAE latent space.

It is well established that better reconstruction does not necessarily imply better diffusability~\cite{VAVAE}.
Instead, many efforts seek to improve diffusability by enhancing latent semantics, but adopt diverse approaches. Some of them~\cite{VAVAE,REPAE} introduce lightweight adapters to \textbf{align VAE latents with semantically rich visual foundation models}, such as DINOv2~\cite{DINOv2} and SigLIP~2~\cite{SigLIP2}.
However, their regularization effect is limited by the teacher's representation.
Other methods shape the latent space through \textbf{specific visual pretraining tasks}, including masked reconstruction~\cite{MAETok}, CLIP-style contrastive training~\cite{VTP}, etc.
Nevertheless, relying on a manually enumerated set of task-specific objectives neither guarantees coverage of the visual semantics needed for generation nor ensures compatibility among their objectives. Moreover, they often compromise reconstruction fidelity, thereby limiting the quality attainable by downstream diffusion models, such as small-text generation. Overall, from the perspective of enhancing latent semantics, the reconstruction--generation dilemma becomes the challenge of \textbf{incorporating rich semantic supervision while preserving reconstruction fidelity}.

In this paper, we find that training a generative AutoEncoder (AE) as the vision encoder of a vision-language model (VLM) offers a simple yet effective training paradigm.
Its advantage is threefold.
\textbf{First}, the scalability of VLM training has been extensively validated~\cite{qwen3vl_report,glm5v}, with diverse visual tasks and large-scale datasets providing rich semantic supervision.
\textbf{Second}, VLM training unifies diverse visual tasks through next-token prediction, so the VAE need not directly accommodate heterogeneous task-specific objectives.
\textbf{Third}, the large language model (LLM) serves as an expressive reader that maps VAE latents to semantic answers, allowing the latents to retain reconstruction details without being overly tailored to specific visual tasks, potentially mitigating the conflict between semantic supervision and reconstruction. 

Under this paradigm, we train a Language-Informed Visual Autoencoder (\ours) that achieves a state-of-the-art reconstruction-generation trade-off. To evaluate how well AEs preserve fine details such as small text on posters and tiny faces in livestreams, we introduce DetailBench, a multi-resolution reconstruction benchmark for complex scenes. \ours outperforms the open-source AEs in Fig.~\ref{fig:teaser}(a) on all three reconstruction benchmarks (ImageNet, OmniDocBench, and DetailBench) and achieves the highest average generation score across five benchmarks under a fixed diffusion training budget. Its generation gains over the FLUX.2 VAE persist at $512^2$ resolution (Fig.~\ref{fig:teaser}(b)). At $256^2$ resolution, the learning curves suggest that using \ours yields a $1.4\times$ speedup in reaching the final GenEval score of the FLUX.2 baseline (Fig.~\ref{fig:teaser}(c)).

More importantly, we further investigate how AE-VLM training improves VAE diffusability and find that language supervision can \textbf{selectively shape how an AE represents individual concepts}. Specifically, we first define a latent-space metric to measure \textbf{semantic invariance} for a given concept, such as color, by examining whether the same semantic change shifts the latent representation in similar directions across different visual contexts. We then synthesize images varying in object shape, count, and color, and conduct a series of toy VLM-based image captioning experiments, each supervising only caption tokens associated with a specific concept, such as color. We observe that language supervision can selectively enhance semantic invariance for the concepts it targets. Experimental results further show that stronger semantic invariance is closely associated with more accurate diffusion velocity predictions in the corresponding domains, linking latent readout to diffusion-based drawing. Beyond toy experiments, we also observe selective gains in downstream generation when we vary the AE-VLM training data while holding diffusion training fixed.

To summarize, our contributions are as follows:
\begin{itemize}
\item We demonstrate that VLM-based autoencoder training offers a \textbf{simple and effective} paradigm for incorporating rich semantic supervision while preserving reconstruction fidelity in Image VAEs.
\item We reveal that vision-language supervision selectively improves latent semantics for the supervised concepts, and establish a statistical link between this improvement and more accurate diffusion velocity predictions.
\item We demonstrate that our Language-Informed Visual Autoencoder (LIVA) achieves a \textbf{state-of-the-art reconstruction--generation trade-off} and introduce \textbf{DetailBench}, a multi-resolution reconstruction benchmark for complex scenes.
\end{itemize}

\section{Related Work}
\label{sec:related_work}

\subsection{Visual Autoencoders for Diffusion}
Many recent studies seek to improve image VAE diffusability by enhancing latent semantics. These approaches can be broadly grouped into three categories. 
(i) Alignment-based methods~\cite{VAVAE,qwen_image2,REPAE} primarily introduce semantic supervision by aligning VAE latents or diffusion features with features from visual foundation models such as DINOv2~\cite{DINOv2}. The quality of this supervision is thus constrained by the representations learned through the teachers' pretraining tasks. 
(ii) Visual-pretraining-based methods~\cite{MAETok,TCAE,VTP} mainly introduce semantic supervision by adapting VAE latents to visual pretraining tasks beyond standard reconstruction, such as masked reconstruction and CLIP-style contrastive learning. These objectives may conflict with one another or with reconstruction. Moreover, the selected tasks may fail to cover all visual semantics needed for generation.
(iii) RAEs~\cite{RAE,ScaleRAE,RAEv2} directly adopt frozen representation encoders and train reconstruction decoders, achieving high diffusability but often struggling to reconstruct fine-grained visual details.

Our work uses VLM training to introduce scalable, rich semantic supervision under a shared next-token prediction objective while retaining reconstruction fidelity.

\subsection{Vision-Language Supervision for Tokenization}
Prior work has explored using vision-language supervision to train discrete image tokenizers for autoregressive image generation. X-Omni~\cite{XOmni} trains a discrete image tokenizer through VLM-based visual understanding tasks, while ETT~\cite{ETT} combines VLM-based caption prediction with the reconstruction objective. Nevertheless, whether language supervision can shape the geometry of continuous AE latents in ways that facilitate diffusion learning remains an open question. While OpenVision~3~\cite{OpenVision3} also supports diffusion-based generation, it applies vision-language supervision to a ViT operating on latents from a frozen VAE, rather than to the VAE itself.

Our work directly trains the generative VAE through VLM supervision and investigates how language supervision shapes its latent space to facilitate diffusion learning.

\subsection{Understanding Latent Diffusability}
Existing work introduces various metrics to probe VAE diffusability, including ImageNet linear probing accuracy~\cite{MAETok}, the spatial frequency spectrum~\cite{SELoss}, the channel eigenspectrum~\cite{SSVAE}, and interpolated FID~\cite{iFID}. Yet these metrics provide limited insight into the connection between concept-specific supervision and diffusion learning. In this paper, we examine how vision-language supervision selectively improves latent representations of specific concepts and how these changes relate to diffusion velocity prediction in the corresponding domains.

\section{Language-Informed Visual Autoencoding}
\label{sec:method}

\begin{figure}[t]
    \centering
    \includegraphics[width=\linewidth]{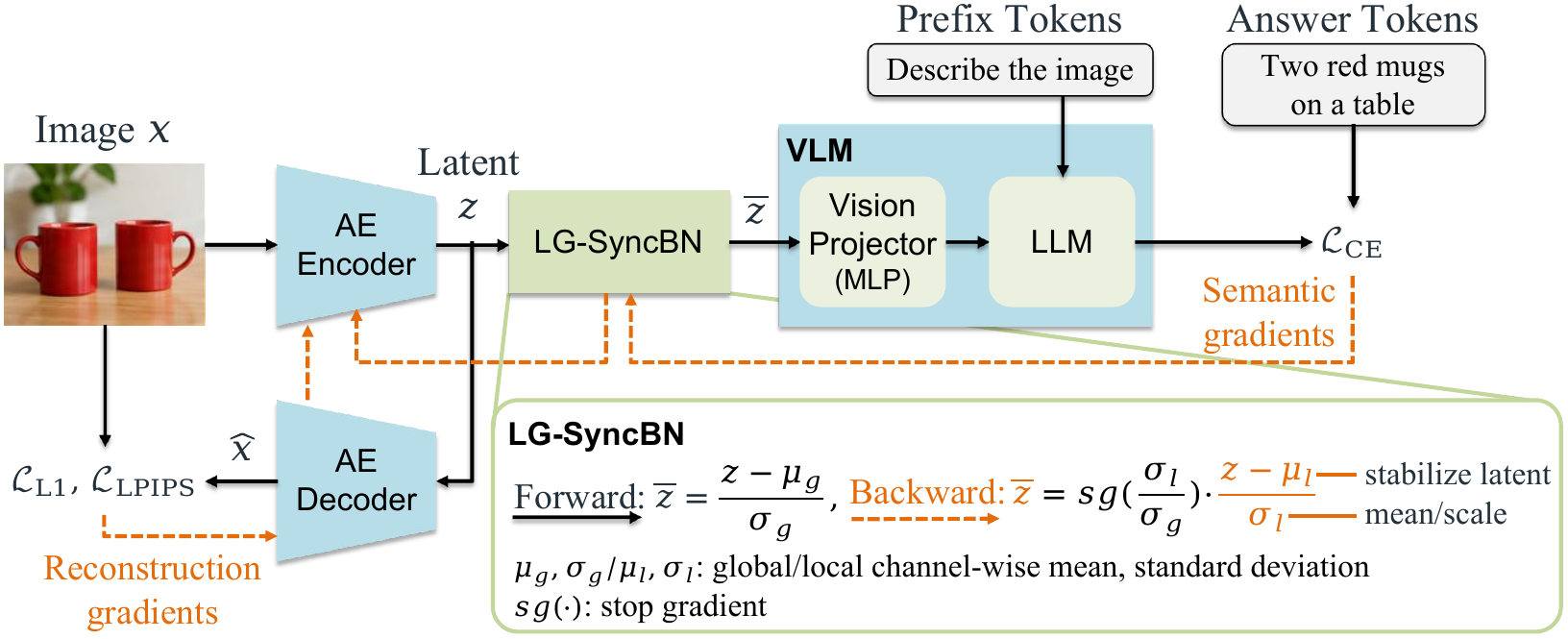}
    \caption{Overview of LIVA training. The AE serves as the vision encoder of a VLM, with its latents normalized by LG-SyncBN and passed to an LLM through an MLP vision projector. All modules are jointly trained with reconstruction and cross-entropy losses. LG-SyncBN suppresses locally uniform shift and scale components in the semantic gradients and thus stabilizes AE training.}
    \label{fig:architecture}
\end{figure}

We seek to improve the diffusability of visual autoencoders through rich semantic supervision while minimizing conflicts with reconstruction. Three insights motivate our use of VLM training to reconcile these objectives:
(i) \textbf{Greater scalability.}
Compared with prior approaches based on visual pretraining tasks such as masked image modeling and contrastive language-image pretraining, or on vision encoders pretrained with these objectives, VLM training supports more diverse visual tasks and draws on extremely large datasets. Its scalability has been extensively validated~\cite{qwen3vl_report,glm5v};
(ii) \textbf{A unified loss formulation.}
VLM training unifies diverse visual tasks through next-token prediction, as demonstrated by numerous models. This introduces diverse semantic supervision through a common objective, avoiding the need to balance heterogeneous task-specific losses;
(iii) \textbf{The LLM can buffer gradients that conflict with reconstruction.}
Lightweight adapters offer limited capacity to reconcile semantic supervision with the detail preservation required for reconstruction. Many existing methods using such adapters improve diffusability at the expense of reconstruction fidelity~\cite{VTP,VAVAE} (Fig.~\ref{fig:teaser}(a)). An expressive LLM may instead serve as a buffer by learning to extract task-relevant semantics from latent representations, relieving the AE of the pressure to discard information irrelevant to the task but essential for reconstruction.

Building on these insights, we present joint AE-VLM training in Sec.~\ref{sec:method_overview}, analyze its selective shaping characteristics in Sec.~\ref{sec:selective_shaping}, and examine how latent-space shaping relates to diffusion in Sec.~\ref{sec:latent_to_diffusion}.

\subsection{VLM-based Autoencoder Training}
\label{sec:method_overview}

As shown in Fig.~\ref{fig:architecture}, we supervise AE latents by training the AE as the vision encoder of a VLM, connected to an LLM through an MLP-based vision projector. All modules are jointly trained. The AE receives language supervision through a cross-entropy loss alongside its reconstruction objective. We use VLM training data, preserving image aspect ratios and allowing different resolutions within each batch. Two additional design choices are made to accelerate and stabilize AE-VLM training.

\textbf{Pretrained autoencoder initialization.} We start from an AE with learned reconstruction ability, whose informative visual latents can accelerate VLM training. Our method therefore builds on existing AE training approaches~\cite{VAVAE,SSVAE} as a second stage to further improve reconstruction and diffusability.

\begin{figure}[t]
    \centering
    \includegraphics[width=\linewidth]{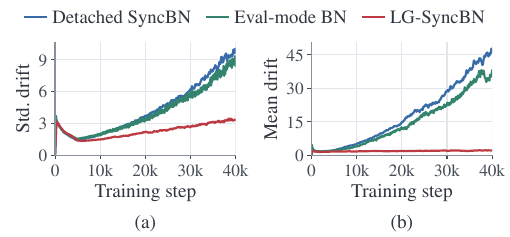}
    \caption{LG-SyncBN limits drift in (a) latent standard deviations and (b) latent means. Drift is the $\ell_2$ distance between running and initial channel statistics. Detached SyncBN shares LG-SyncBN's forward pass but stops gradients through batch statistics, while Eval-mode BN~\cite{REPAE} normalizes with running statistics.}
    \label{fig:lg_syncbn_drift}
\end{figure}

\textbf{Latent normalization with LG-SyncBN.} We insert a normalization layer between the AE encoder and vision projector so that VLM supervision directly acts on the normalized latents used for downstream diffusion. Prior work~\cite{REPAE} uses BatchNorm (BN) in evaluation mode during AE updates, omitting derivatives through batch statistics. This forgoes BN's suppression of gradient components along uniform shift and scale directions~\cite{BatchNorm}. In AE-VLM training, we observe substantial drift in latent means and scales under both eval-mode BN and detached SyncBN (Fig.~\ref{fig:lg_syncbn_drift}), which can destabilize training. We therefore introduce local-gradient synchronized batch normalization (LG-SyncBN). Under distributed training, let $\rvz$ denote a latent on a given rank, and let $(\vmu_\ell,\vsigma_\ell)$ and $(\vmu_g,\vsigma_g)$ denote the local and global channelwise means and standard deviations, respectively. Using the batch-renormalization identity~\cite{BatchRenorm}, we compute
\begin{equation}
    \bar{\rvz}
    = \frac{\rvz-\vmu_\ell}{\vsigma_\ell}\,
      \operatorname{sg}\!\left(\frac{\vsigma_\ell}{\vsigma_g}\right)
      +\operatorname{sg}\!\left(\frac{\vmu_\ell-\vmu_g}{\vsigma_g}\right),
    \label{eq:lg_syncbn}
\end{equation}
where $\operatorname{sg}$ denotes stop-gradient. The forward value equals $\frac{\rvz-\vmu_g}{\vsigma_g}$, using statistics from the large global batch for stable normalization. During backpropagation, gradients flow through the local statistics $\vmu_\ell$ and $\vsigma_\ell$, suppressing locally uniform shift and scale components in the language gradient passed to the latents, thereby stabilizing AE training.

\textbf{Overall training.} We optimize the AE with
\begin{equation}
    \mathcal{L}_{\mathrm{AE}}
    = \mathcal{L}_{\mathrm{L1}}+\lambda_1\mathcal{L}_{\mathrm{LPIPS}}+\lambda_2\mathcal{L}_{\mathrm{CE}},
    \label{eq:autoencoder_loss}
\end{equation}
where $\mathcal{L}_{\mathrm{L1}}$ and $\mathcal{L}_{\mathrm{LPIPS}}$ are the pixel and perceptual reconstruction losses~\cite{LPIPS}, and $\mathcal{L}_{\mathrm{CE}}$ is the language cross-entropy loss. The coefficient $\lambda_1$ weights LPIPS, while $\lambda_2$ controls the language gradient received by the AE encoder. Following Qwen-Image-VAE-2.0~\cite{qwen_image2}, we omit KL regularization and adversarial training to improve performance and training stability. After joint training, we directly use the AE's saved running statistics for latent normalization in downstream diffusion training.

\subsection{Selectively Shaping Latent Semantics}
\label{sec:selective_shaping}

Observing that the AE-VLM-trained LIVA has better diffusability (as shown in Fig.~\ref{fig:teaser}), we investigate how this training changes the latent space.

\textbf{Measuring semantic invariance.}
Our key insight is that semantic identity can remain invariant across visual contexts. For example, ``Autoencoder'' remains the same word when written on different backgrounds, and green and red squares are both squares. Since a concept's representation is difficult to isolate directly from a latent, we probe its invariance through controlled semantic changes. Specifically, we examine whether the same semantic change induces similar latent changes across visual contexts. We refer to this consistency as \textbf{semantic invariance} and quantify it below. Let $\rvx_{s,b}$ denote an image with semantic state $s$ (e.g., the text ``cat'') and visual context $b$ (e.g., a white background), and let $\bar{\rvz}(\rvx)$ denote its flattened, normalized latent. For a semantic change $s\!\to\!s'$ (e.g., changing the text from ``cat'' to ``cut''), we define the semantic invariance score $\mathcal{S}$ as
\begin{equation}
    \begin{gathered}
        \Delta\bar{\rvz}_b^{s\to s'} = \bar{\rvz}(\rvx_{s',b})-\bar{\rvz}(\rvx_{s,b}),\\
        \mathcal{S} = \mathbb{E}_{s,s',b,b'}\,
        [\cos(\Delta\bar{\rvz}_b^{s\to s'},\,\Delta\bar{\rvz}_{b'}^{s\to s'})].
    \end{gathered}
    \label{eq:semantic_invariance}
\end{equation}
where $b'$ denotes another visual context (e.g., a green background), and $\cos(\cdot,\cdot)$ denotes cosine similarity. The expectation averages over quadruples $(s,s',b,b')$ separately for each concept (e.g. text), varying both the semantic change and the pair of visual contexts. Higher $\mathcal{S}$ indicates that the same semantic change follows a more consistent latent direction across contexts.

\begin{figure}[t]
    \centering
    \includegraphics[width=\linewidth]{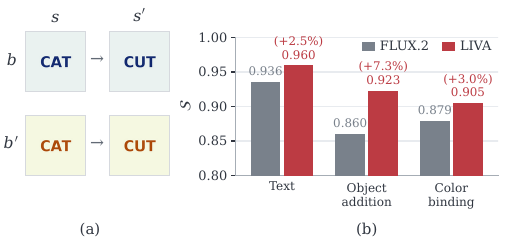}
    \caption{Illustration of semantic invariance and its improvement with LIVA.
    (a) Example of the same text change across two visual contexts.
    (b) Semantic invariance comparison at $256^2$ resolution.}
    \label{fig:flux_s_comparison}
\end{figure}

We observe that LIVA trained from the FLUX.2 VAE exhibits improved semantic invariance for various concepts, including text, object addition, and color binding, as shown in Fig.~\ref{fig:flux_s_comparison}. Intuitively, a more semantically invariant latent space may associate a concept in a prompt with more consistent velocity across images, making diffusion learning easier. We test this hypothesis in Sec.~\ref{sec:latent_to_diffusion}.

\begin{figure}[t]
    \begin{minipage}[t]{0.30\linewidth}
        \vspace{0pt}
        \centering
        \includegraphics[width=\linewidth]{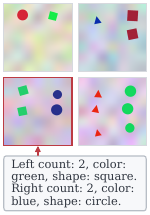}
        \captionsetup{font=footnotesize,skip=3pt}
        \caption{Toy training examples for selectively shaping semantic invariance.}
        \label{fig:selective_exp_example}
    \end{minipage}\hfill
    \begin{minipage}[t]{0.68\linewidth}
        \vspace{0pt}
        \captionof{table}{Comparison of semantic invariance under reconstruction-only and concept-specific language supervision. Changes are relative to the pretrained FLUX.2 VAE. It is observed that language supervision selectively shapes latent semantic invariances.}
        \label{tab:selective_shaping}
        \centering
        \footnotesize
        \setlength{\tabcolsep}{3pt}
        \begin{tabular}{@{}lrrr@{}}
        \toprule
        Supervision & Color $\mathcal{S}$ & Shape $\mathcal{S}$ & Count $\mathcal{S}$ \\
        \midrule
        Recon. only & $-0.6\%$ & $-2.0\%$ & $-6.5\%$ \\
        \midrule
        Recon. + Color & $\mathbf{+3.1\%}$ & $-0.6\%$ & $+2.9\%$ \\
        Recon. + Shape & $+2.5\%$ & $\mathbf{+3.0\%}$ & $+5.2\%$ \\
        Recon. + Count & $+2.3\%$ & $+0.0\%$ & $\mathbf{+6.2\%}$ \\
        \bottomrule
        \end{tabular}
    \end{minipage}
\end{figure}

\textbf{Selectively shaping semantic invariance.} We further conduct toy experiments to examine whether latent-space shaping under AE-VLM training changes accordingly with vision-language supervision. Specifically, we synthesize an image-caption dataset in which images vary in object count, shape, and color, and captions describe these attributes (Fig.~\ref{fig:selective_exp_example}). Starting from the same pretrained AE~\cite{flux2}, we train four AEs on this dataset for 600 steps each. The first uses reconstruction loss alone; the other three use AE-VLM training with the cross-entropy loss restricted to color, shape, or count value tokens in the captions, respectively.
We evaluate each trained AE's semantic invariance for all three concepts on a test set. We make the following observations from Table~\ref{tab:selective_shaping}:
(i) Reconstruction-only training reduces $\mathcal{S}$ for all three concepts.
(ii) Vision-language supervision selectively shapes the latent space: \textbf{each concept attains its highest $\mathcal{S}$ when its own tokens are supervised}.

These observations motivate us to next study whether semantic invariance in a specific domain affects diffusion learning in the corresponding domain.

\subsection{From Latent Semantics to Diffusion Learning}
\label{sec:latent_to_diffusion}

We begin by measuring the velocity prediction accuracy of diffusion models trained with different AEs. For an image $\rvx$ from a given domain (e.g. the geometric graphics in Fig.~\ref{fig:selective_exp_example}), let $\mathrm{AE}^{i}(\rvx)$ denote its normalized encoding by the $i$-th AE. The ground-truth velocity is $\rvv^i(\rvx, \rvepsilon)=\rvepsilon-\mathrm{AE}^{i}(\rvx)$, where $\rvepsilon$ is a Gaussian noise sample. Given the noisy latent at noise level $t$ and a generation prompt $p$, the diffusion model trained with this AE predicts $\hat{\rvv}^i(\rvx, \rvepsilon, p, t)$. We measure the cosine similarity between the predicted and ground-truth velocities rather than MSE to reduce the influence of differences in latent energy across AEs. Furthermore, we evaluate velocity accuracy only within the semantically relevant foreground region indicated by the mask $\mathcal{M}_{\rvx}$, such as the region occupied by the geometric objects. This excludes large background regions unrelated to the semantics of interest. We average thousands of evaluations across images $\rvx$, noises $\rvepsilon$, generation prompts $p$, and noise levels $t$ to obtain a robust velocity accuracy estimate $\mathcal{A}^i$:
\begin{equation}
    \mathcal{A}^i = \mathbb{E}_{\rvx,\rvepsilon,p,t}\!\left[
        \cos\!\left(\mathcal{M}_{\rvx} 
        \hat{\rvv}^i(\rvx, \rvepsilon, p, t),\,
        \mathcal{M}_{\rvx}
        \rvv^i(\rvx, \rvepsilon)\right)
    \right].
    \label{eq:velocity_accuracy}
\end{equation}
All evaluation samples are shared across AEs. Similarly, we robustly estimate the $i$-th AE's semantic invariance $\mathcal{S}^i$ by averaging thousands of evaluations across domain-specific semantic changes and visual context pairs.

We examine the correlation between $\mathcal{S}$ and $\mathcal{A}$ in synthetic geometric and text images, similar to the examples in Fig.~\ref{fig:selective_exp_example} and Fig.~\ref{fig:flux_s_comparison}(a), respectively. For \textbf{geometric images}, we use the mean semantic invariance $\mathcal{S}_{\mathrm{geo}}$ for color binding, spatial relations, and object addition because these images contain multiple concepts. Visual context pairs differ in background, object size, position, brightness, etc. We compare 25 AEs, including open-source VAEs~\cite{flux2,qwen_image2,glm_image,zimage,VTP} and our self-trained AEs. To fairly compare AEs with different channels, we patchify latents when needed to obtain a common spatial grid at $\frac{1}{16}$ of the image resolution and measure $\mathcal{S}_{\mathrm{geo}}$ in each AE's leading $64$ PCA channels. The corresponding diffusion models are trained on approximately 35B image tokens at $256^2$ resolution. For \textbf{text images}, diffusion models are trained on approximately 70B image tokens at $256\times256$ resolution and 45B image tokens at $512\times512$ resolution, and we measure $\mathcal{S}_{\mathrm{text}}$ at $512^2$ resolution. Due to compute constraints, 10 AEs are compared, including the pretrained FLUX.2 VAE and $9$ finetuned variants, all with 128-channel latents.

\begin{figure}[t]
    \centering
    \includegraphics[width=\linewidth]{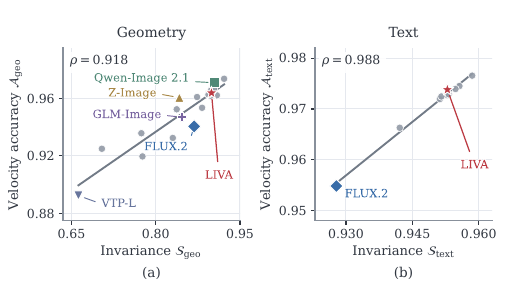}
    \caption{Semantic invariance highly correlates with velocity prediction accuracy in (a) geometric and (b) text images. Here $\rho$ is Spearman correlation.}
    \label{fig:latent_velocity_correlation}
\end{figure}

\textbf{Correlation between semantic invariance and velocity prediction accuracy.} Since prompt-specified semantics often emerge early in denoising, we average velocity prediction accuracy over the relatively high-noise interval $t\in [0.6, 0.9]$. Fig.~\ref{fig:latent_velocity_correlation} shows strong Spearman correlations between semantic invariance $\mathcal{S}$ and velocity prediction accuracy $\mathcal{A}$ in both domains: $\rho=0.918$ for geometric images and $\rho=0.988$ for text images. These correlations establish an empirical link between latent space and diffusion learning. Together, Secs.~\ref{sec:selective_shaping} and~\ref{sec:latent_to_diffusion} provide empirical evidence that \textbf{vision-language supervision} could selectively improve \textbf{semantic invariance}, and stronger invariance is associated with more accurate \textbf{diffusion velocity predictions} in the corresponding domain. 
Since text-to-image generation performance also depends on the AE decoder, diffusion schedule, and inference hyperparameters, our experiments in Tab.~\ref{tab:specific_gain} further test this link end to end by examining whether domain-specific vision-language supervision yields selective gains in downstream generation performance, as suggested by our analysis.

\section{Experiments}
\label{sec:experiment}

\subsection{Experimental Setup}
\textbf{Architecture.} We apply AE-VLM training to two pretrained AEs, the off-the-shelf FLUX.2 VAE~\cite{flux2} and our own DCAE~\cite{DCAE} with a global skip connection~\cite{qwen_image2}, yielding FLUX2-\ours and DCAE-\ours, respectively. We use FLUX2-\ours (referred to as \ours above) for our main experiments and DCAE-\ours to test whether AE-VLM training generalizes across pretrained AEs. AE-VLM training uses Qwen3-1.7B~\cite{qwen3_report} as the LLM. We adopt Transfusion~\cite{Transfusion} as the diffusion architecture, with Qwen3-1.7B as the default backbone and GLM-4.7-Flash (30B-A3B)~\cite{glm47} for larger-scale experiments. Each sequence consists of text tokens followed by noisy latent tokens, with causal attention over the text tokens and bidirectional attention among the noisy latent tokens. AE latents are patchified when needed so that the resulting token grid is $\frac{1}{16}$ of the image resolution, both in diffusion and in AE-VLM training.

\textbf{Data.} An internally collected, diverse dataset of image-text pairs is used for both AE-VLM training and diffusion training, covering photography and text-dense scenes. AE-VLM training additionally uses VLM data such as OCR and grounding. We evaluate AE reconstruction on the object-centric ImageNet and the document-centric OmniDocBench~\cite{qwen_image2}. We further introduce \textbf{DetailBench}, a multi-resolution test set of 100 images selected for their high density of small, semantically important details. In such scenes, even small reconstruction errors can make text illegible, distort facial features, or obscure a heatmap. DetailBench spans resolutions from 0.25 to 9.4 megapixels and comprises 25 text-dense posters and infographics, 45 images with small faces, and 30 images from academic papers, including flowcharts and maps.

\begin{table*}[t]
\centering
\caption{Comparison of reconstruction and generation performance across AEs. ``FLUX.2 Recon. CT'' denotes continued training of the FLUX.2 VAE with reconstruction losses only.}
\label{tab:main_exp}
\setlength{\tabcolsep}{4pt}
\resizebox{\linewidth}{!}{%
\begin{tabular}{@{}llccccccccc@{}}
\toprule
\multirow{2}{*}{Method} & \multirow{2}{*}{Setting} & \multicolumn{3}{c}{Reconstruction PSNR (dB)} & \multicolumn{6}{c}{Generation} \\
\cmidrule(lr){3-5} \cmidrule(l){6-11}
 & & ImageNet & OmniDoc & DetailBench & GenEval & GenExam & WISE & T2I-CoRe & DPG & Avg. \\
\midrule
\rowcolor{gray!10}
\multicolumn{11}{@{}l}{\textit{ViT-backbone AutoEncoders}} \\
RAEv2-k7~\cite{RAEv2} & f16c1024 & 24.98 & 17.97 & 23.31 & 75.2 & 30.6 & 91.5 & 47.1& 71.8 & 63.2 \\
VTP-L~\cite{VTP} & f16c64 & 27.19 & 18.69 & 26.48 & 77.9 & 39.2 & 91.3 & 48.4 & 75.3 & 66.4\\
\midrule
\rowcolor{gray!10}
\multicolumn{11}{@{}l}{\textit{VAEs}} \\
VA-VAE~\cite{VAVAE} & f16c32 & 27.71 & 17.50 & 23.95 & 75.0 & 23.5 & 91.0 & 45.5 & 76.1 & 62.2\\
REPA-E ~\cite{REPAE} & f16c32 & 27.87 & 17.63 & 24.50 & 81.5 & 26.4 & 91.2 & 50.0 & 78.6 & 65.5\\
Z-Image~\cite{zimage} & f8c16 & 32.97 & 26.24 & 33.92 & 75.5 & 23.2 & 89.9 & 42.9 & 74.2 & 61.1\\
GLM-Image~\cite{glm_image} & f8c16 & 33.74 & 26.65 & 35.88 & 75.5 & 24.8 & 89.6 & 43.9 & 73.1 & 61.4\\
Qwen-Image 2.1~\cite{qwen_image2} & f16c64 & 33.27 & 27.00 & 34.33 & 77.4 & 26.1 & 91.0 & 45.0 & 74.4 & 62.8\\
FLUX.2~\cite{flux2} & f8c32 & 34.47 & 27.72 & 34.20 & 82.3 & 26.5 & 91.0 & 49.2 & 77.7 & 65.3\\
\color{black!55}FLUX.2 Recon. CT & \color{black!55}f8c32 & \color{black!55}36.69 & \color{black!55}31.43 & \color{black!55}39.06 & \color{black!55}75.4 & \color{black!55}20.8 & \color{black!55}87.9 & \color{black!55}43.1 & \color{black!55}73.2 & \color{black!55}60.1\\
\textbf{FLUX2-\ours} & f8c32 & \textbf{36.83} & \textbf{30.21} & \textbf{38.39} & \textbf{83.4} & \textbf{41.6} & 91.8 & 
50.9 & \textbf{78.9} & \textbf{69.3}\\
\color{black!55}DCAE-Baseline & \color{black!55}f8c32 & \color{black!55}34.79 & \color{black!55}29.48 & \color{black!55}35.40 & \color{black!55}81.5 & \color{black!55}25.9 & \color{black!55}91.4 & \color{black!55}47.8 & \color{black!55}75.8 & \color{black!55}64.5 \\
\textbf{DCAE-\ours} & f8c32 & 36.20 & 28.78 & 36.71 & 82.4 & \textbf{41.6} & \textbf{92.4} & \textbf{52.5} & 77.7 & \textbf{69.3}\\
\bottomrule
\end{tabular}
}
\end{table*}

\textbf{Training Details.} We pretrain our DCAE with a downsampling factor of 8 and 32 latent channels on 3B image tokens at mixed resolutions, using the reconstruction loss and VFLoss~\cite{VAVAE} weighted by 0.4. AE-VLM training uses the Muon optimizer with a learning rate of $2\times10^{-4}$ for the LLM and AdamW with a learning rate of $5\times10^{-5}$ for the AE. The cross-entropy gradient weight $\lambda_2$ on the AE latents is 0.4 for DCAE-LIVA and 0.1 for FLUX2-LIVA, while the LPIPS weight $\lambda_1$ is 1. FLUX2-\ours and DCAE-\ours are trained on 14B and 7B image tokens in AE-VLM training, respectively. All diffusion models are trained under a flow-matching objective with velocity prediction, using AdamW with a learning rate of $10^{-4}$. Within each comparison, we keep the diffusion training data and image-token budget fixed across AEs (70B image tokens at $256^2$ resolution in Tab.~\ref{tab:main_exp}). We use the same diffusion training schedule for the FLUX.2 VAE and our AEs. For other baselines, we follow their official configurations where available.

\subsection{Comprehensive Comparison with Existing AEs}
We compare the reconstruction-generation trade-off of \ours with that of existing open-source state-of-the-art (SOTA) diffusion autoencoders, including ViT autoencoders built primarily on visual pretraining (e.g., VTP)~\cite{RAEv2,VTP} and VAEs represented by those of FLUX.2 and Qwen-Image 2.1~\cite{VAVAE,zimage,glm_image,REPAE,qwen_image2,flux2}. On DetailBench, RAEv2-k7 and VTP-L reconstruct images using $256\times256$ tiles with a 64-pixel overlap to accommodate their decoders' positional encodings. Generation is evaluated on diverse public T2I benchmarks~\cite{geneval,genexam,WISE,t2i_corebench,dpg_bench}. For a fair comparison, we omit both intermediate supervision and internal guidance for RAEv2-k7 since we do not use REPA~\cite{REPA} for VAE-based diffusion models.

\begin{figure}[t]
    \centering
    \begin{minipage}[c]{0.24\linewidth}
        \centering
        \includegraphics[width=\linewidth]{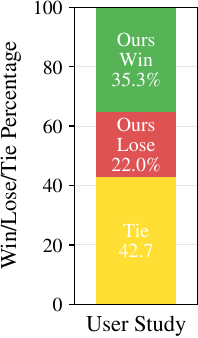}
    \end{minipage}\hfill
    \begin{minipage}[c]{0.74\linewidth}
        \centering
        \includegraphics[width=\linewidth]{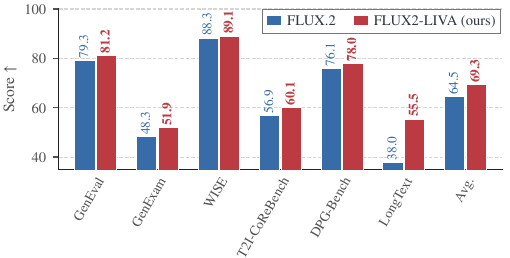}
    \end{minipage}
    \par\smallskip
    \makebox[0.25\linewidth]{(a)}\hfill\makebox[0.73\linewidth]{(b)}
    \caption{FLUX2-\ours improves generation quality across resolutions and diffusion backbones. (a) User study between FLUX2-\ours and the FLUX.2 baseline at $512^2$ resolution. (b) Generation scores with GLM-4.7-Flash (30B-A3B) as the diffusion backbone at $256^2$ resolution.}
    \label{fig:backbone_consis}
\end{figure}

\begin{figure*}[t]
    \centering
    \includegraphics[width=\linewidth]{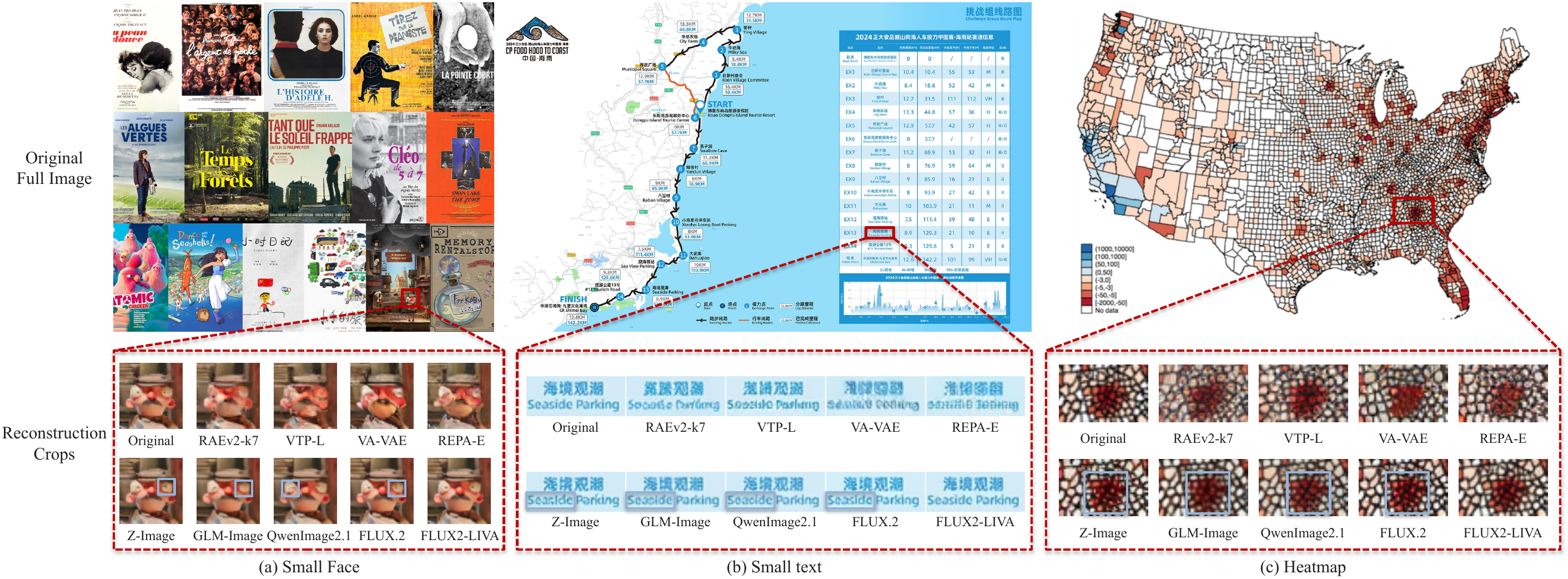}
    \caption{Qualitative comparison of reconstruction on DetailBench. Blue boxes highlight reconstruction artifacts. Baseline reconstructions exhibit artifacts such as distorted faces, illegible text, and color or shape deviations.}
    \label{fig:recons_vis}
\end{figure*}

\textbf{SOTA reconstruction-generation performance.} We make three observations from Tab.~\ref{tab:main_exp}.
(i) Continued training of the FLUX.2 VAE with reconstruction losses alone (FLUX.2 Recon. CT) improves PSNR on all three benchmarks but lowers the average generation score significantly. Note that the regularization used to train the FLUX.2 VAE is not open-sourced. Starting from the same pretrained VAE, AE-VLM training retains most of these reconstruction gains and raises the average generation score by a large margin.
(ii) FLUX2-\ours achieves higher PSNR than every open-source baseline on each of the three reconstruction benchmarks. The gap in reconstruction fidelity is particularly large for RAEv2-k7, VTP-L, and VA-VAE, which may limit the upper bound of their generation quality. Fig.~\ref{fig:recons_vis} illustrates how FLUX2-\ours better preserves facial features, text legibility, and colors.
(iii) FLUX2-\ours achieves the highest average generation score, outperforming every open-source baseline on each of the five benchmarks. Notably, at $256^2$ resolution, \ours yields especially large gains over FLUX.2 on text- and diagram-heavy benchmarks, including GenExam (Tab.~\ref{tab:main_exp}) and LongText (Fig.~\ref{fig:backbone_consis}(b)). At $512^2$ resolution, the gains are more evenly distributed across benchmarks (Fig.~\ref{fig:teaser}(b)). We attribute these large gains at $256^2$ in part to our rich language supervision on text- and knowledge-intensive tasks, which helps diffusion models acquire challenging generation capabilities even at this low resolution. The strong GenExam performance of VTP-L, which uses image-text alignment, lends further support to this interpretation.

\begin{figure*}[t]
    \centering
    \includegraphics[width=\linewidth]{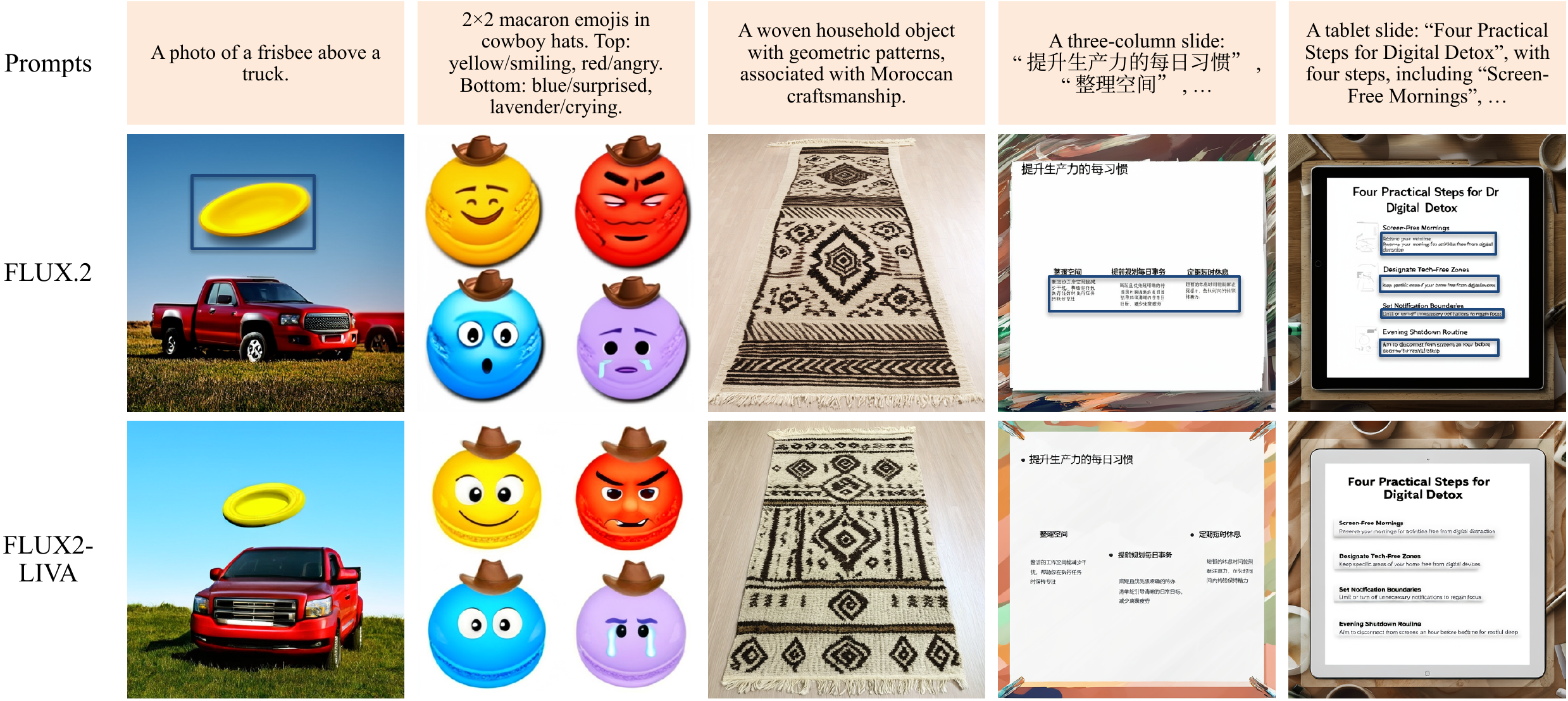}
    \caption{Qualitative comparison of generation between FLUX.2 and FLUX2-LIVA at $512^2$ resolution. Blue boxes highlight generation artifacts. FLUX2-LIVA improves visual quality in the first three columns and text rendering in the last two.}
    \label{fig:gen_512_vis}
\end{figure*}

\textbf{Generalization across pretrained AEs, resolutions and diffusion backbones.} We further observe the following: 
(i) AE-VLM training also improves the reconstruction-generation trade-off of our pretrained DCAE (the DCAE-Baseline and DCAE-LIVA rows in Tab.~\ref{tab:main_exp}).
(ii) After further diffusion training on 45B image tokens at $512^2$ resolution, FLUX2-\ours consistently outperforms FLUX.2 across benchmarks, particularly on text-related tasks in GenExam, T2I-CoReBench, and LongText (Fig.~\ref{fig:teaser}(b)). Qualitative results (Fig.~\ref{fig:gen_512_vis}) and a user study (Fig.~\ref{fig:backbone_consis}(a)) support these gains. The user study uses prompts sampled from four benchmarks: GenEval, DPG, T2I-CoRe, and LongText. In total, we collect $1200$ anonymous paired comparison annotations, with the results showing that FLUX2-\ours outperforms FLUX.2 by a 13.3~pp win-rate margin.
(iii) With GLM-4.7-Flash (30B-A3B) as the diffusion LLM, FLUX2-\ours also achieves markedly better generation performance than FLUX.2 after training on approximately 0.6T image tokens at $256^2$ resolution (Fig.~\ref{fig:backbone_consis}(b)).

\textbf{Comparison with feature alignment.} We further examine whether introducing semantic supervision through feature alignment with VFLoss~\cite{VAVAE} can yield comparable gains in diffusability during continued training of the FLUX.2 VAE. As shown in Tab.~\ref{tab:ct_ablation}, adding VFLoss mitigates the degradation in diffusability observed under reconstruction-only training. Nevertheless, only AE-VLM training improves diffusability over the pretrained FLUX.2 VAE among the three continued training strategies.

\begin{table}[t]
\centering
\caption{Effect of continued training on the diffusability of the FLUX.2 VAE. Diffusion models are trained at $256^2$ on 35B image tokens.}
\label{tab:ct_ablation}
\begin{tabular}{lc}
\toprule
Method & GenEval Score \\
\midrule
Pretrained FLUX.2 & 74.7\\
Recon. only & 66.1\\
Recon. + VFLoss~\cite{VAVAE} & 73.5\\
FLUX2-\ours & \textbf{80.2}\\
\bottomrule
\end{tabular}
\end{table}

\subsection{Selective Gains in the Supervised Domains}
\label{sec:selective_gains}
Here we examine how changes in AE-VLM training data affect downstream generation quality in the corresponding domains. Specifically, we conduct four AE-VLM training runs and train a diffusion model with each resulting AE: a \emph{photo-only} baseline using only photographic image-text pairs, and three variants that incorporate domain-specific data. These data comprise OCR data, image-text pairs with detailed descriptions of human bodies and limbs, and image-to-SVG-code (Image2SVG) data consisting primarily of scientific charts (e.g., bar and pie charts) and mathematics and physics problems, respectively. In each variant, domain-specific data account for 20\% of the training data, with photographic data reduced to 80\%. All four diffusion models use the same training data and training settings, and they are trained on 70B image tokens at $256^2$ resolution and then on 45B image tokens at $512^2$ resolution. We evaluate domain-specific text-to-image generation quality on LongText-Bench~\cite{longtext}, OneIG-Portrait~\cite{oneig_portrait}, and StructT2I~\cite{structt2i}, respectively. For OneIG-Portrait, we use Gemini-4-Argon with evaluation prompts from EvalMuse~\cite{evalmuse} to primarily assess body abnormalities in generated images. StructT2I evaluates text-to-image generation of structured visuals, including charts, tables, and mathematical problems, closely matching the Image2SVG training data.

\begin{table}[t]
\centering
\caption{Domain-specific generation gains and cross-domain trade-offs under different AE-VLM training data mixtures.}
\label{tab:specific_gain}
\setlength{\tabcolsep}{2pt}
\resizebox{\linewidth}{!}{%
\begin{tabular}{@{}lcccc@{}}
\toprule
AE-VLM data & GenEval & LongText & OneIG-Portrait & StructT2I \\
\midrule
Photo only & 81.8 & 83.7 & 69.3 & 38.0 \\
\midrule
Photo + OCR & 82.1 & \textbf{85.5} & 68.8 & 39.7 \\
Photo + body captions & \textbf{82.9} & 82.7 & \textbf{71.5} & 38.3 \\
Photo + Image2SVG & 81.2 & 84.3 & 70.0 & \textbf{40.7} \\
\bottomrule
\end{tabular}
}
\end{table}

Tab.~\ref{tab:specific_gain} shows that \textbf{the highest score on each domain-specific benchmark is achieved when the AE receives supervision from the corresponding domain}. This mirrors the pattern in Tab.~\ref{tab:selective_shaping}, where each concept attains its highest semantic invariance when its own tokens are supervised.

In the Appendix, we provide additional ablations on the invariance-velocity correlation, the cross-entropy loss weight, AE initialization, and module freezing in AE-VLM training. We also present examples of domain-specific training data, describe the construction of DetailBench, and provide more implementation details.

\section{Conclusion}
\label{sec:conclusion}

We show that training an image autoencoder as the vision encoder of a VLM is a simple and effective way to incorporate rich semantic supervision while preserving reconstruction fidelity. We further find that vision-language supervision can selectively improve semantic invariance for the supervised concepts, and stronger invariance is closely associated with more accurate diffusion velocity predictions in the corresponding domains. The resulting \ours achieves a better reconstruction-generation trade-off than existing VAEs and accelerates diffusion training.

{
    \small
    \bibliographystyle{ieeenat_fullname}
    \bibliography{main}
}

\appendix
\setcounter{section}{0}
\setcounter{table}{0}
\setcounter{figure}{0}
\setcounter{equation}{0}
\renewcommand{\thesection}{\Alph{section}}
\renewcommand{\theHsection}{appendix.\Alph{section}}
\renewcommand{\thetable}{A\arabic{table}}
\renewcommand{\theHtable}{appendix.A\arabic{table}}
\renewcommand{\thefigure}{A\arabic{figure}}
\renewcommand{\theHfigure}{appendix.A\arabic{figure}}
\renewcommand{\theequation}{A\arabic{equation}}
\renewcommand{\theHequation}{appendix.A\arabic{equation}}
\maketitleappendix
\section{More Ablations on the Correlation between Semantic Invariance and Velocity Prediction Accuracy}
\label{supp:correlation}

\begin{figure}[h]
    \centering
    \includegraphics[width=\linewidth]{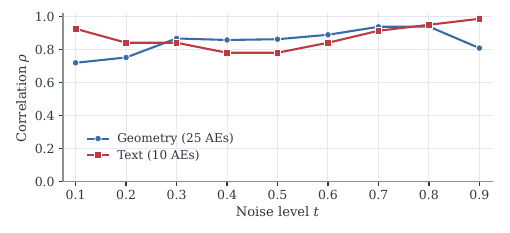}
    \caption{Spearman correlation $\rho$ between semantic invariance and velocity prediction accuracy measured at each noise level $t$.}
    \label{supp:fig:noise}
\end{figure}

\textbf{Correlation sensitivity to the noise level.}
We study how the Spearman correlation $\rho$ between semantic invariance $\mathcal{S}$ and velocity prediction accuracy $\mathcal{A}$ varies with the noise level $t$ in Fig.~\ref{supp:fig:noise}. It is observed that the correlation remains strong and robust in both the geometry and text domains over $t\in[0.1,0.9]$. When velocity prediction accuracy is averaged across all evaluated noise levels, the resulting Spearman correlation with semantic invariance exceeds 0.8 in the geometry domain and 0.9 in the text domain. We also observe that the correlations of geometry and text follow different trends as $t$ varies. A possible explanation is that geometric objects and text take shape at different stages of denoising.

\begin{figure}[h]
    \centering
    \includegraphics[width=\linewidth]{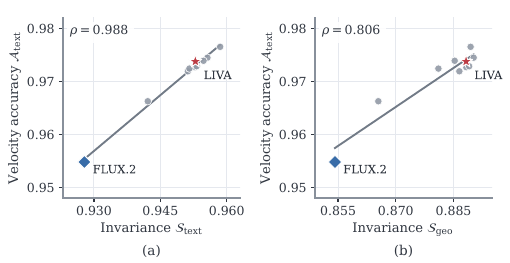}
    \caption{Velocity prediction accuracy on text images correlates more strongly with text semantic invariance. (a) Text velocity accuracy against text semantic invariance, reproduced from Fig.~\ref{fig:latent_velocity_correlation}(b). (b) The same velocity accuracy against geometric semantic invariance, computed on all 128 latent channels.}
    \label{supp:fig:cross_domain}
\end{figure}

\textbf{Domain specificity of the correlation.} We further test whether semantic invariance measured in a given domain is more closely associated with velocity prediction accuracy in that domain. For the ten AEs in Fig.~\ref{fig:latent_velocity_correlation}(b), we compute the Spearman correlation of velocity prediction accuracy on text images $\mathcal{A}_{\mathrm{text}}$ with text semantic invariance $\mathcal{S}_{\mathrm{text}}$ and with geometric semantic invariance $\mathcal{S}_{\mathrm{geo}}$. As shown in Fig.~\ref{supp:fig:cross_domain}, both $\mathcal{S}_{\mathrm{geo}}$ and $\mathcal{S}_{\mathrm{text}}$ correlate well ($>0.8$) with text velocity predictions, while $\mathcal{S}_{\mathrm{text}}$ exhibits a stronger correlation ($>0.95$). This suggests that manually defined semantic invariances may partially overlap, for example by capturing shared latent representational capabilities for basic visual elements such as line segments and colors. Nevertheless, they retain domain specificity overall.

\section{Effects of Cross-Entropy Loss Weight and AE Initialization}
\label{supp:loss_init_ablation}

\begin{figure}[t]
    \centering
    \includegraphics[width=0.8\linewidth]{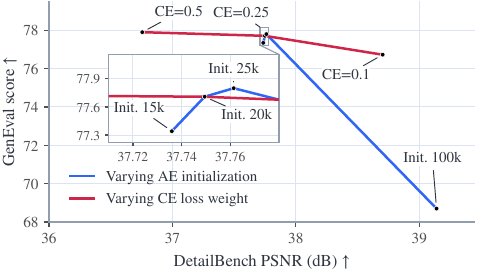}
    \caption{Effects of the cross-entropy loss weight (red) and AE initialization (blue) on the reconstruction-generation trade-off.}
    \label{supp:fig:loss_init_ablation}
\end{figure}

We further examine how the cross-entropy loss weight $\lambda_2$ and the choice of pretrained AE affect the reconstruction-generation trade-off after AE-VLM training with several DCAE variants, as shown in Fig.~\ref{supp:fig:loss_init_ablation}. We make two observations:
(i) Increasing the cross-entropy loss weight tends to improve AE diffusability, but the gains saturate at large weights, while reconstruction fidelity deteriorates as the weight increases.
(ii) At a fixed cross-entropy loss weight, AE-VLM training is relatively insensitive to the choice of checkpoint during early DCAE pretraining, as the blue curve in Fig.~\ref{supp:fig:loss_init_ablation} shows. Here pretrained DCAE checkpoints are obtained at different iterations of the same pretraining run. However, a pretrained AE with very high reconstruction quality can still exhibit poor diffusability after AE-VLM training, as the ``Init. 100k'' point shows. One possible explanation is a mismatch between the directions favored by reconstruction and diffusability in AE parameter space, making it harder to steer an AE more specialized in reconstruction toward better diffusability.

Taken together, these results suggest that AE-VLM training should start from a pretrained AE with moderate rather than excessive reconstruction pretraining. The cross-entropy loss weight is typically tuned within $0.1$--$0.5$ to balance reconstruction fidelity and diffusability.

\section{Effect of Freezing the LLM during AE-VLM Training}
\label{supp:design_ablation}

We compare freezing the LLM with jointly training all modules during AE-VLM training, starting from the FLUX.2 VAE in both cases. As shown in Tab.~\ref{supp:tab:llm_freeze}, freezing the LLM leads to a small gain in reconstruction PSNR on DetailBench but also a clear drop in downstream generation quality. Two factors may explain this observation. First, because the LLM is pretrained on text only, freezing its parameters limits its ability to read semantics from continuous visual latents and provide effective language supervision to the AE. Second, a trainable LLM provides capacity to absorb visually insensitive gradient components or those that conflict with reconstruction details; when the LLM is frozen, this optimization pressure may concentrate on the lightweight projector and the AE encoder, hindering effective shaping of latent semantic structure.

\begin{table}[ht]
\centering
\caption{Ablation on freezing vs.\ jointly training the LLM during AE-VLM training.}
\label{supp:tab:llm_freeze}
\setlength{\tabcolsep}{4pt}
\begin{tabular}{@{}lcc@{}}
\toprule
AE-VLM Setting & DetailBench PSNR & GenEval \\
\midrule
Frozen LLM & 38.60 & 80.1 \\
Trainable LLM (\ours) & 38.39 & 83.4 \\
\bottomrule
\end{tabular}
\end{table}

\section{Training Cost of AE-VLM Training}
\label{supp:cost}

We clarify the additional computational cost introduced by AE-VLM training here. Importantly, the LLM and vision projector are used only to provide language supervision during AE-VLM training and are discarded afterward. Consequently, \ours introduces no additional parameters or computational overhead during AE inference or during downstream diffusion training and sampling. Besides, AE-VLM training is a one-time cost: the resulting AE can be directly reused to train downstream diffusion models across different parameter scales and resolutions. Compared with diffusion model training, which often consumes hundreds of billions or even tens of trillions of image tokens, the additional compute required for AE-VLM training represents only a small fraction.

Tab.~\ref{supp:tab:cost} compares the AE training cost for DCAE-\ours across two pipelines, measured in H100 GPU hours: (1) ``Recon.\ + VFLoss (long)'', which continues training the AE with only reconstruction and VF losses until reaching the target reconstruction level; and (2) our two-stage pipeline, which first performs lightweight pretraining initialization with reconstruction and VF losses (``Recon.\ + VFLoss init.'') and then conducts joint AE-VLM training. It can be observed that simply extending single-stage training struggles to further improve generation quality and can even cause degradation, leaving little benefit from prolonged training. In contrast, DCAE-\ours simultaneously improves both reconstruction and generation through AE-VLM training at a modest additional cost of 410 GPU hours.

\begin{table}[ht]
\centering
\caption{Comparison of AE training cost in H100 GPU hours and downstream performance.}
\label{supp:tab:cost}
\setlength{\tabcolsep}{3.5pt}
\resizebox{\linewidth}{!}{%
\begin{tabular}{@{}lccc@{}}
\toprule
Training Pipeline & GPU Hours & DetailBench PSNR & GenEval \\
\midrule
Recon. + VFLoss (long) & 480 & 36.37 & 77.6 \\
\midrule
\ding{172}~Recon. + VFLoss init. & 160 & 35.40 & 81.5 \\
\ding{173}~AE-VLM Training & 730 & 36.71 & 82.4 \\
\ding{172}+\ding{173}~Total (\ours) & 890 & 36.71 & 82.4 \\
\bottomrule
\end{tabular}%
}
\end{table}

\begin{figure*}[t]
\centering
\begin{minipage}[t]{0.47\textwidth}
  \centering\small\textbf{VLM training data}
\end{minipage}\hfill
\begin{minipage}[t]{0.47\textwidth}
  \centering\small\textbf{T2I benchmark}
\end{minipage}
\par\smallskip
\begin{minipage}[t]{0.47\textwidth}
  \centering
  \includegraphics[width=\linewidth,height=1.55in,keepaspectratio]{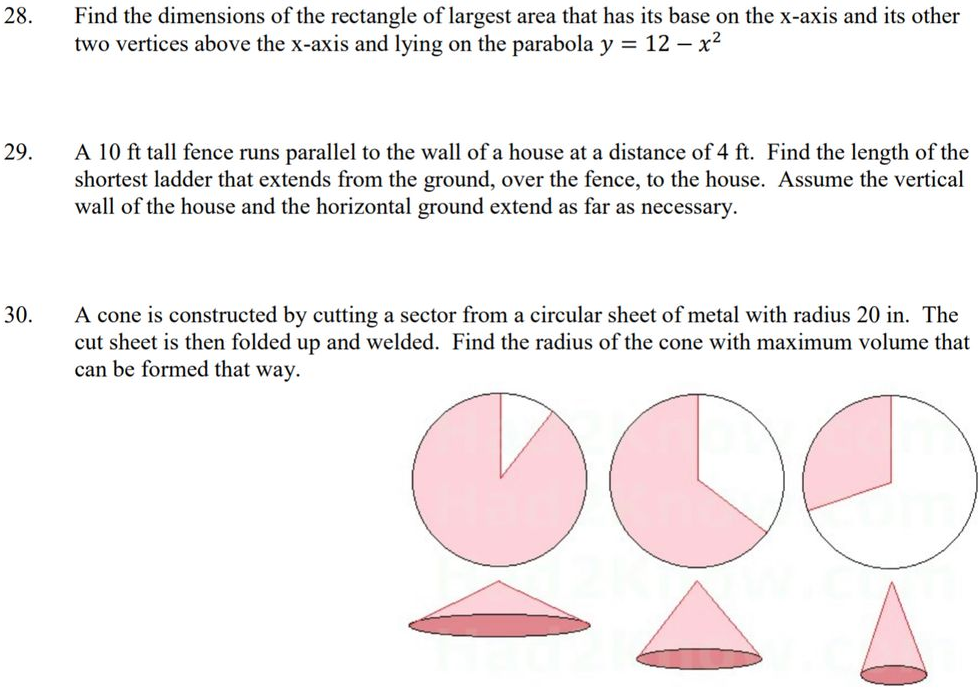}
  \par\smallskip
  \raggedright\footnotesize
  \textbf{Supervision:} 28. Find the dimensions of the rectangle of largest area that has its base on the x-axis and its other two vertices above the x-axis and lying on the parabola $y=12-x^2$ \ldots
\end{minipage}\hfill
\begin{minipage}[t]{0.47\textwidth}
  \centering
  \includegraphics[width=\linewidth,height=1.55in,keepaspectratio]{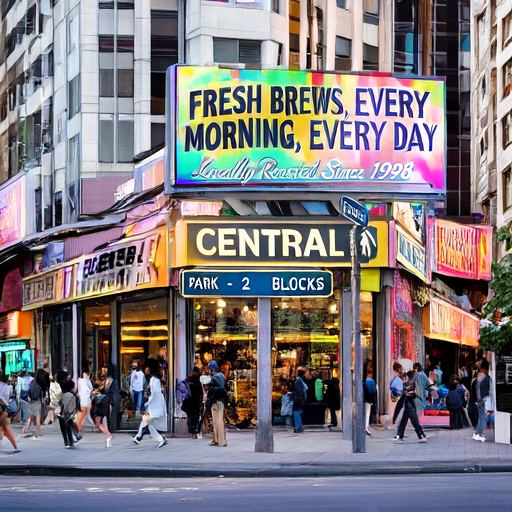}
  \par\smallskip
  \raggedright\footnotesize
  \textbf{Prompt:} ...colorful billboard that clearly reads ``FRESH BREWS, EVERY MORNING, EVERY DAY'', \ldots\ clearly labeled ``CENTRAL PARK - 2 BLOCKS'', \ldots
\end{minipage}
\par\smallskip
{\small (a)}

\medskip
\begin{minipage}[t]{0.47\textwidth}
  \centering
  \includegraphics[width=\linewidth,height=1.55in,keepaspectratio]{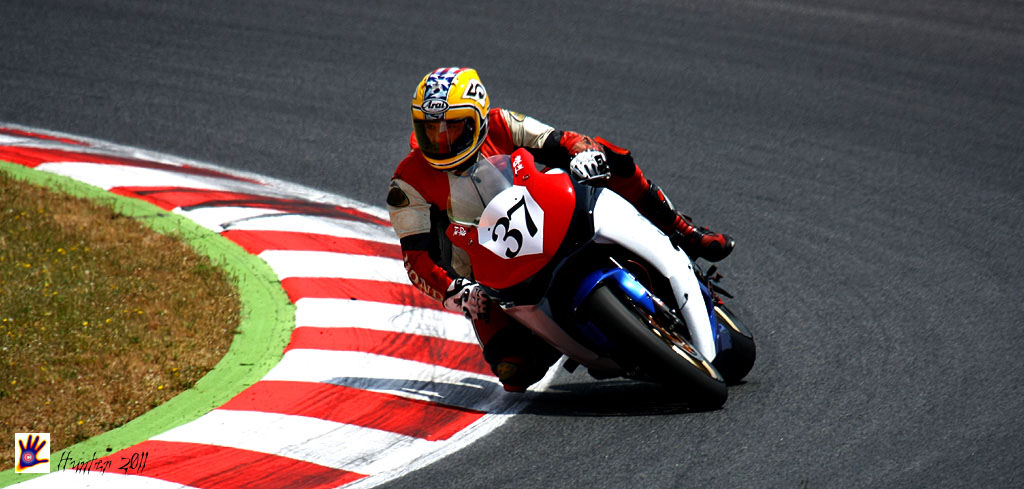}
  \par\smallskip
  \raggedright\footnotesize
  \textbf{Supervision:} His right arm reaches low toward the inside of the turn, the gloved right hand gripping the right handlebar beside the lower edge of the red nose fairing, \ldots
\end{minipage}\hfill
\begin{minipage}[t]{0.47\textwidth}
  \centering
  \includegraphics[width=\linewidth,height=1.55in,keepaspectratio]{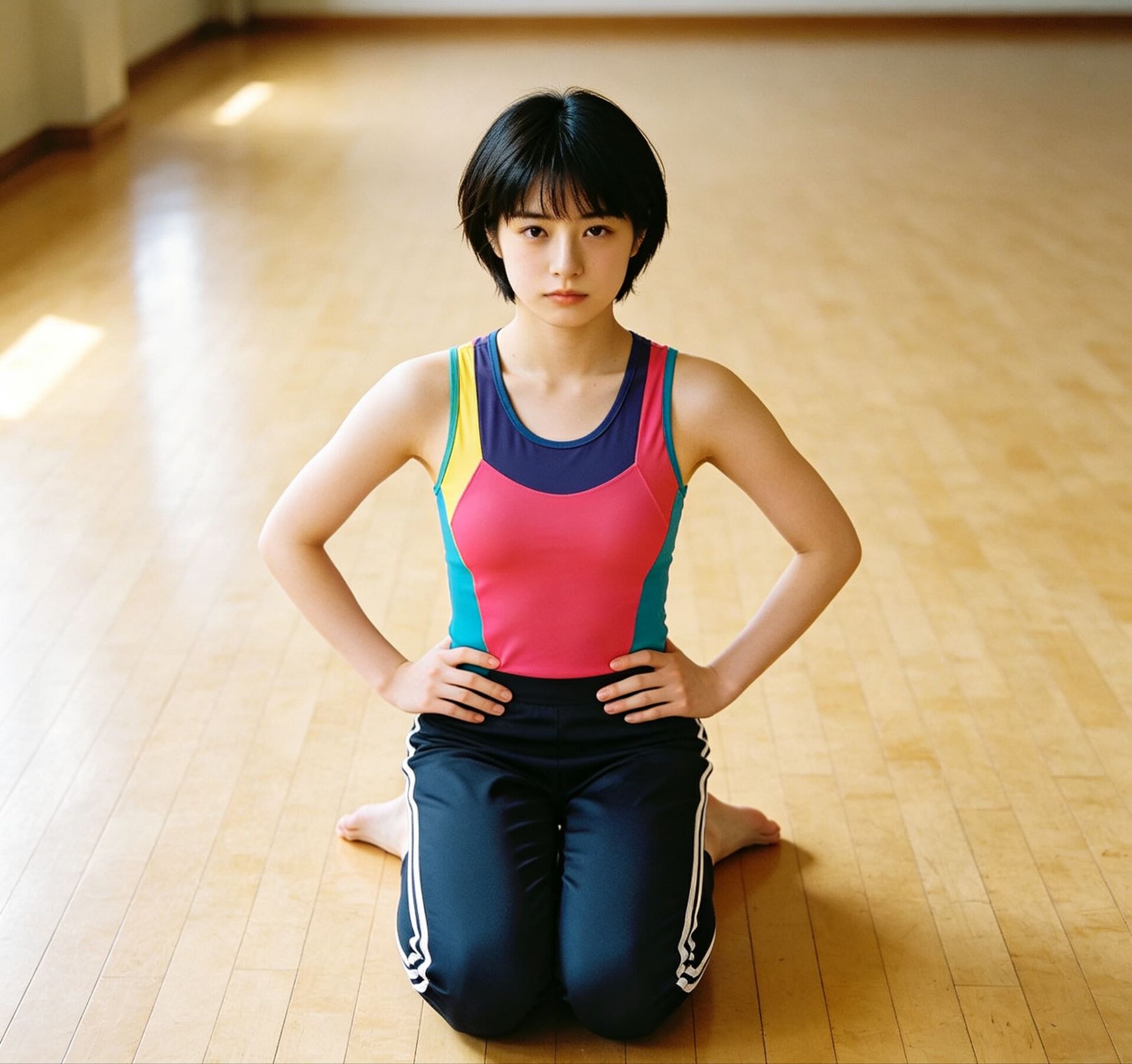}
  \par\smallskip
  \raggedright\footnotesize
  \textbf{Prompt:} A young woman kneeling on a polished wooden floor, her hands assertively placed on her hips. She is dressed in vibrant fitness clothing that stands out against her pale bare feet.
\end{minipage}
\par\smallskip
{\small (b)}

\medskip
\begin{minipage}[t]{0.47\textwidth}
  \centering
  \includegraphics[width=\linewidth,height=1.55in,keepaspectratio]{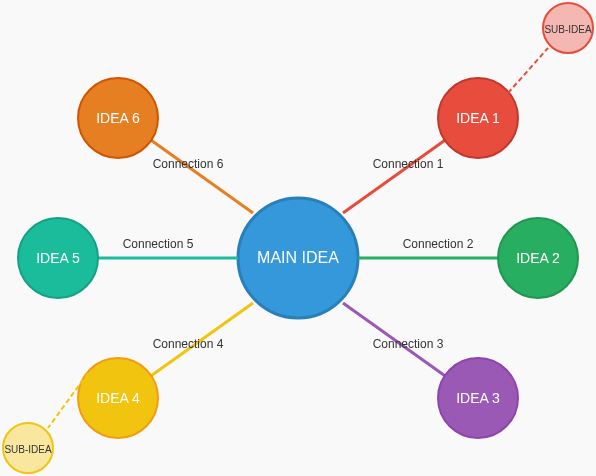}
  \par\smallskip
  \raggedright\footnotesize
  \textbf{Supervision:} \textless{}circle cx="300" cy="300" r="60" fill="\#3498db"
  stroke="\#2980b9" stroke-width="3"/\textgreater{}
\textless{}line x1="345" y1="255" x2="450" y2="180"
  stroke="\#e74c3c" stroke-width="3"/\textgreater{}...
\end{minipage}\hfill
\begin{minipage}[t]{0.47\textwidth}
  \centering
  \includegraphics[width=\linewidth,height=1.55in,keepaspectratio]{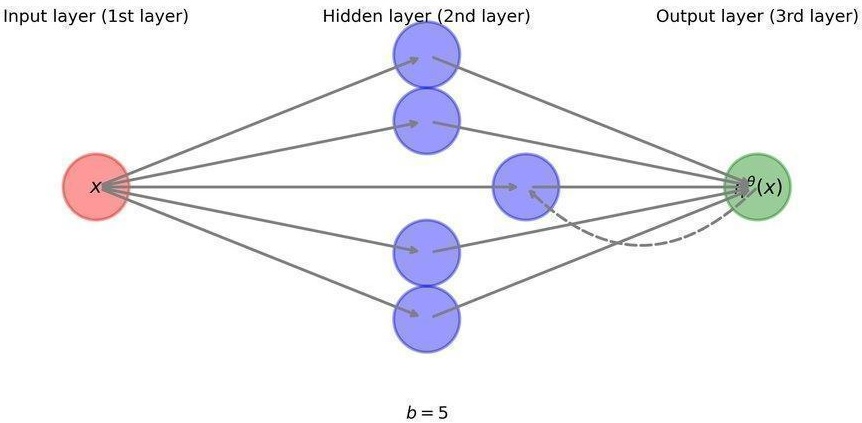}
  \par\smallskip
  \raggedright\footnotesize
  \textbf{Prompt:} Schematic diagram of a 3-layer feedforward neural network. \ldots\ five blue circular nodes \ldots\ the middle blue node is horizontally shifted to the right, \ldots\ a single green output node labeled ``g(x)'' \ldots
\end{minipage}
\par\smallskip
{\small (c)}
\caption{Domain-specific VLM training data and corresponding T2I benchmark examples. Left: a VLM training image and its supervision. Right: a corresponding benchmark image and its prompt. (a) OCR and LongText-Bench. (b) Body caption and OneIG-Portrait. (c) Image2SVG and StructT2I.}
\label{supp:fig:data}
\end{figure*}

\section{Domain-Specific Training Data Examples}
\label{supp:data}

To visualize the relation between the domain-specific data used for AE-VLM training and the evaluated benchmarks in Sec.~\ref{sec:selective_gains} more intuitively, Fig.~\ref{supp:fig:data} shows examples of the three types of domain-specific AE-VLM training data alongside their corresponding T2I benchmarks. In Fig.~\ref{supp:fig:data}(a), the \textbf{OCR} training data mainly consist of Chinese or English document images paired with transcriptions, whereas LongText-Bench requires the T2I model to generate text-rich natural images. In Fig.~\ref{supp:fig:data}(b), the \textbf{Body-caption} training data mainly consist of human-centric photographs paired with captions that describe each person's pose in detail, whereas OneIG-Portrait requires the T2I model to generate human-centric images. In Fig.~\ref{supp:fig:data}(c), the \textbf{Image2SVG} training data mainly consist of structured graphics, such as mind maps or figures from mathematics or physics problems, paired with SVG code that draws them, whereas StructT2I requires the T2I model to generate similar images containing geometric structures and text. Intuitively, AE-VLM training encourages the AE to make semantics such as text, human limbs, and charts more readable in its latent space, thereby making the corresponding semantics easier for the diffusion model to learn.

\section{More Implementation Details}
\label{supp:impl}

\subsection{Construction of DetailBench}
\label{supp:detailbench}

To minimize the influence of existing compression artifacts and image blur on reconstruction evaluation, we select the text and face subsets from 13{,}923 lossless PNG images, using the variance of the Laplacian as a measure of sharpness.

\textbf{Small text.} We select 25 images based on OCR character counts and image sharpness. Each selected image contains over 1{,}250 recognized characters, and 60\% of the images contain CJK characters.

\textbf{Small faces.} We detect faces using MTCNN with a confidence threshold of 0.9 and prioritize images containing many faces, at least one of which is narrower than 30 pixels. After manual inspection, we retain 45 images containing 6--36 faces each.

\textbf{Fine geometric structures.} We additionally collect 30 high-resolution images from academic papers, including flowcharts, maps, and scientific plots, to evaluate the reconstruction of fine structures such as thin lines, small arrows, and color boundaries.

\subsection{Semantic Invariance Experiment Details}
\label{supp:invariance}

\begin{figure*}[t]
    \centering
    \includegraphics[width=\linewidth]{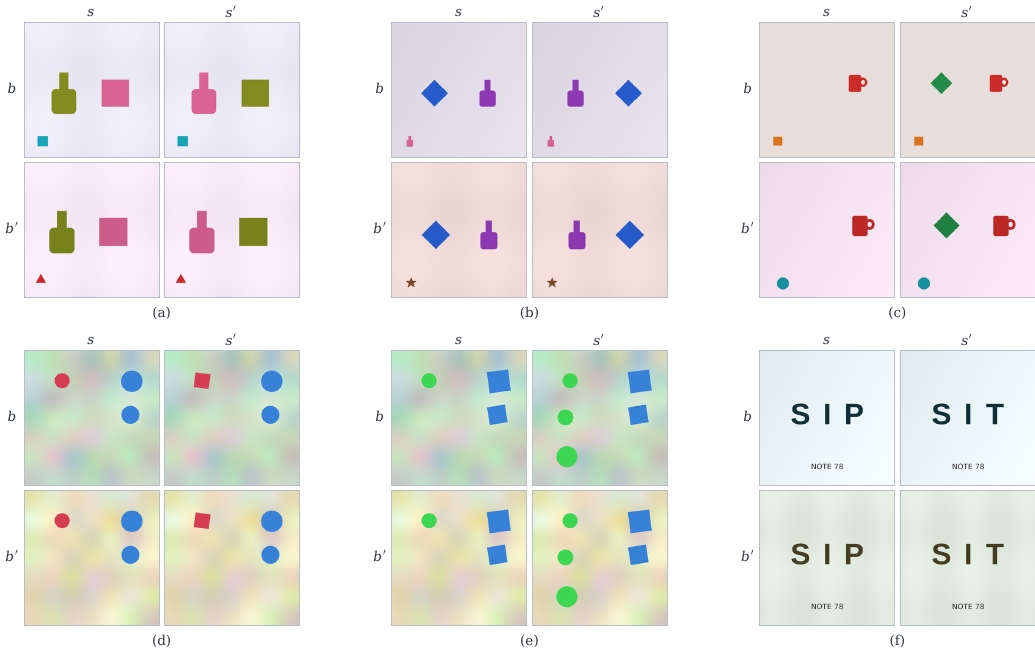}
    \caption{Example quadruples for measuring semantic invariance. In each panel, columns show a semantic change $s\!\to\!s'$ and rows show two visual contexts $b$ and $b'$. (a) Color binding. (b) Spatial relation. (c) Object addition. (d) Shape. (e) Count. (f) A character change in an English word.}
    \label{supp:fig:invariance_examples}
\end{figure*}

\textbf{Semantic changes and visual contexts in evaluating semantic invariance.} All semantic invariance scores are measured on synthetic images, which allow us to apply a semantic change while controlling the visual context. For geometric concepts in Figs.~\ref{fig:flux_s_comparison},~\ref{fig:selective_exp_example},~\ref{fig:latent_velocity_correlation}(a) and Tab.~\ref{tab:selective_shaping}, each $256^2$ image contains flat-colored objects on a simple background. Specifically, \textbf{color binding} swaps the colors of two objects; \textbf{spatial relation} swaps their positions; and \textbf{object addition} adds an object at an empty position, as illustrated in Fig.~\ref{supp:fig:invariance_examples}(a--c). For the \textbf{shape} and \textbf{count} measurements in Fig.~\ref{fig:selective_exp_example} and Tab.~\ref{tab:selective_shaping}, we change the shape or number of objects, with the latter similar to \textbf{object addition}. Visual context changes include changes in the background, object size, position, and brightness, the presence of an unrelated small object, or combinations of these factors. Examples are shown in Fig.~\ref{supp:fig:invariance_examples}(d--e).

For text images in Figs.~\ref{fig:flux_s_comparison}(b) and~\ref{fig:latent_velocity_correlation}(b), we replace individual characters in English and Chinese text and vary the text color and background, as illustrated in Fig.~\ref{supp:fig:invariance_examples}(f).

\textbf{Selective supervision details.} For the experiments in Fig.~\ref{fig:selective_exp_example} and Tab.~\ref{tab:selective_shaping}, the training set contains 17{,}496 images, covering all $3^6=729$ combinations of the count (1--3), color (red, green, or blue), and shape (circle, square, or triangle) of the left and right object groups, with 24 renderings per combination. Renderings vary in the background and in object positions and sizes. The test set used to measure semantic invariance is rendered independently of the training set. Each caption lists the six attribute values in a fixed template. We apply the cross-entropy loss only to the two value tokens of the supervised concept, shown in bold below:

\begin{itemize}
  \item Color supervision: ``Left count: 2, color: \textbf{red}, shape: circle. Right count: 1, color: \textbf{blue}, shape: square.''
  \item Shape supervision: ``Left count: 2, color: red, shape: \textbf{circle}. Right count: 1, color: blue, shape: \textbf{square}.''
  \item Count supervision: ``Left count: \textbf{2}, color: red, shape: circle. Right count: \textbf{1}, color: blue, shape: square.''
\end{itemize}

Before the selective supervision experiments, we train the LLM and vision projector on the general image-text data for 10k steps, followed by 100 warmup steps on the toy dataset, keeping the FLUX.2 VAE frozen throughout. All four ablation runs start from the same LLM and projector weights so that these modules can adequately distinguish semantics in the VAE latents during the ablations. We then train all modules for 600 steps in each language-supervised run, while the reconstruction-only run updates the AE alone for the same number of steps.

\textbf{Correlation experiment details.} The AEs compared in Fig.~\ref{fig:latent_velocity_correlation} include open-source VAEs and FLUX.2 and DCAE variants that we train by varying the training data and other hyperparameters. For each AE, we average velocity prediction accuracy over 100 geometric images or 400 text images, four paraphrased prompts per image (two in English and two in Chinese), three noise samples, and four noise levels $t\in\{0.6,0.7,0.8,0.9\}$. This gives 4{,}800 evaluations for geometric images and 19{,}200 for text images. All evaluation images, prompts, and noise samples are shared across AEs.

To fairly compare geometric semantic invariance across the 25 AEs in Fig.~\ref{fig:latent_velocity_correlation}(a), whose channel counts range from 64 to 128, we project each AE's normalized latents onto its 64 leading principal components before computing $\mathcal{S}_{\mathrm{geo}}$. PCA is fitted on ImageNet validation images. The AEs in Figs.~\ref{fig:flux_s_comparison} and~\ref{fig:latent_velocity_correlation}(b) all have 128-channel latents, so $\mathcal{S}_{\mathrm{text}}$ is computed using all channels. The foreground mask $\mathcal{M}_{\rvx}$ is derived from the bounding box of the objects or text, dilated by 16 pixels.

\subsection{More Training Details}
\label{supp:training}

\textbf{DCAE pretraining.} Our DCAE-\ours in Tab.~\ref{tab:main_exp} has 400M parameters, with approximately 200M each in the encoder and decoder. Its first-stage training uses a VF loss weight of 0.4, with a cosine margin of 0.35 and a distance-matrix margin of 0.15. The ablation in Fig.~\ref{supp:fig:loss_init_ablation} uses a smaller 208M DCAE with the same f8c32 latent configuration, whose first-stage training also uses a VF loss weight of 0.4.

\textbf{AE-VLM training.}
The training data combine image captioning with several VLM tasks. The captioning data cover photographs, infographics, text-dense images, and human-centric images with detailed body captions, while the VLM tasks include OCR, grounding, chart and document understanding, and general visual question answering. The LLM and vision projector are trained with a fixed cross-entropy loss weight of 0.1. The coefficient $\lambda_2$ in Eq.~(\ref{eq:autoencoder_loss}) is implemented through gradient scaling at the AE latents and therefore changes only the language gradient received by the AE. Each training sequence packs image-text samples up to a maximum length of 16{,}384 tokens. AE-VLM training runs on H100 GPUs.

\textbf{Diffusion training and sampling.}
Diffusion models are trained on image-caption pairs covering photographs, infographics, and text-dense images, with the same maximum sequence length of 16{,}384 tokens, on 96 Ascend 910B NPUs. For the FLUX.2 VAE and our AEs, timesteps are sampled from a logit-normal distribution with a resolution-dependent shift $e^{\mu}$, where $\mu$ increases linearly from 1.0 at 256 image tokens to 1.15 at 4{,}096 image tokens. Since the methods use different official sampling schedules, we use the same Euler sampler for all models, with 40 steps and a guidance scale of 4, for a fair comparison.

\textbf{Evaluation of the generated images.} For GenEval, GenExam, WISE-Verified, and T2I-CoReBench, we generate images from enhanced long prompts to match the long-caption distribution used for diffusion training. We use the same judge models as the official implementations for GenExam (GPT-5), WISE-Verified (Qwen3.5-35B-A3B), T2I-CoReBench (Gemini-2.5-Flash), LongText-Bench (Qwen2.5-VL-7B-Instruct), and StructT2I (Qwen2.5-VL-72B-Instruct). For DPG-Bench and OneIG-Portrait, we instead use more powerful judge models than their official defaults, namely Qwen2.5-VL-7B-Instruct (replacing mPLUG-large) and Gemini-4-Argon (replacing Qwen2.5-VL-7B-Instruct), respectively. The evaluation prompts for OneIG-Portrait are adopted from EvalMuse to assess body abnormalities in generated images.

\FloatBarrier

\end{document}